\documentclass{article} 
\usepackage{xspace}
\usepackage{tikz}
\usepackage{listings}
\usepackage{xcolor}

\usepackage{enumitem}

\newcommand{\name}{\mbox{AquaPIC}\xspace} 
\newcommand{\fullname}{Augmenting Quantization with Prefetched Input-wise Compensation\xspace}

\newcommand{\ipc}{IPC\xspace}
\newcommand{\ipcfullname}{input-partition-wise compensation\xspace}

\newcommand{\para}[1]{\noindent \textbf{#1.}\xspace}

\definecolor{plotorange}{RGB}{253, 138, 107}
\definecolor{plotgreen}{RGB}{135, 168, 142}

\usepackage{iclr2027_conference,times}

\usepackage{amsmath,amsfonts,bm}

\def\eqref#1{equation~\ref{#1}}

\def\1{\bm{1}}

\def\vx{{\bm{x}}}

\DeclareMathAlphabet{\mathsfit}{\encodingdefault}{\sfdefault}{m}{sl}
\SetMathAlphabet{\mathsfit}{bold}{\encodingdefault}{\sfdefault}{bx}{n}

\def\sL{{\mathbb{L}}}

\DeclareMathOperator*{\argmin}{arg\,min}

\usepackage{hyperref}

\usepackage{url}

\usepackage{booktabs}       
\usepackage{amsfonts}       
\usepackage{nicefrac}       
\usepackage{microtype}      
\usepackage[table]{xcolor}         
\usepackage{graphicx}
\usepackage{subcaption}
\usepackage{tikz}
\usetikzlibrary{matrix, positioning, fit, backgrounds, shapes}
\usepackage{float}

\usepackage{amsmath}
\usepackage{amssymb}
\usepackage{mathtools}
\usepackage{amsthm}
\usepackage{lipsum}
\usepackage{multirow}
\usepackage{array}
\usepackage{makecell}
\usepackage{bm}
\usepackage{dsfont}
\usepackage{tabto}
\usepackage{wrapfig}
\usepackage{algorithm}
\usepackage[noend]{algpseudocode}
\usepackage[normalem]{ulem}
\useunder{\uline}{\ul}{}
\usepackage{multicol}
\usepackage{cleveref}

\title{\name: Boosting On-device LLM Quantization via Prefetching Input-wise Compensation}

\author{Sangwoo Kwon, 
Seojune Lee, 
Juyoung Kim, 
Seung Yul Lee, 
Jae W. Lee
\thanks{Corresponding author.} \\
Seoul National University\\
\texttt{\{kwonsw055, leeseojune, loveif897, triomphant1, jaewlee\}@snu.ac.kr}  \\
}

\iclrfinalcopy 
\begin{document}

\maketitle
\lhead{Accepted as a conference paper at ICLR 2027.}

\begin{abstract}
Post-training quantization (PTQ) enables efficient local LLM inference, but aggressive quantization can substantially degrade accuracy. Recovering this lost accuracy typically requires additional correction data, but the gains are constrained by limited device memory budget. Prefetching correction data from second-tier memory can overcome this capacity limit, yet limited transfer bandwidth constrains their size, making compact low-rank compensation particularly suitable for this setting. We introduce input-partition-wise compensation (IPC), which exploits additional second-tier capacity by storing specialized low-rank compensators for different input regions without increasing the amount of data fetched per input. Building on IPC, \name combines output-error-aligned clustering, shared block-level partitions, and a lightweight residual-based partition estimator to select and prefetch compensators while the preceding block executes. Across two LLMs and two quantization methods, \name improves zero-shot accuracy under 2-bit quantization by 6.8 percentage points on average over the strongest same-rank baselines, while incurring only 2.26\% average latency overhead across discrete GPU and unified memory setups.
\end{abstract}

\section{Introduction}

Local deployment of large language models (LLMs) has gained increasing attention due to its advantages in data privacy~\citep{wang2025empowering}, low latency~\citep{xu2024ondevice}, and personalization~\citep{li2025mobillm}. These benefits enable applications ranging from Vision--Language--Action model-powered robotics~\citep{kim2024openvla} to personalized LLM agents~\citep{li2024personal}, where accurate and responsive local inference is critical.
Despite these advantages, achieving both low latency and high accuracy remains difficult under local GPU constraints. 
Local LLM inference is memory-bound in two ways: the small per-device batch size makes token generation bandwidth-bound, while the lack of multi-GPU scale-out caps memory capacity, limiting the deployable model size and thus accuracy.

Post-training quantization (PTQ) addresses these constraints by reducing parameter precision without retraining the model, lowering both memory footprint and memory traffic~\citep{frantar2022gptq, lin2024awq, tseng2024quip}. This reduction enables larger models to fit within constrained local GPU memory while also decreasing weight-fetch overhead.
Any device memory left over after quantization can be used to further improve accuracy.
Techniques such as sparse outlier preservation~\citep{dettmers2023spqr,lee2024owq}, mixed-precision quantization~\citep{llm-mq,huang2024slim,dpllm}, and low-rank compensation~\citep{zeroquant-v2,lqer,qera} use this remaining memory to retain or add higher-fidelity information.
Each of them, however, requires device memory to store the correction data and adds latency to apply it during inference. For on-device LLMs under strict memory budgets, the former is the binding constraint: the achievable accuracy gain is bounded by how much correction data fits in device memory.

To overcome this limitation, a promising approach is to prefetch corrective data from secondary-tier storage (e.g., host memory or SSD) on demand. By keeping only the corrective data required for the currently executing attention/FFN block in device memory, this approach lets the total amount of corrective data scale with secondary-tier capacity rather than device memory, enabling far larger accuracy gains.
Prefetching, however, turns the capacity limit into a transfer limit. The corrective data for the next block must arrive within the current block's execution time, over a link (e.g., PCIe) with one to two orders of magnitude less bandwidth than device memory. This caps the payload that can be fetched per block.

Low-rank compensation~\citep{zeroquant-v2,lqer,qera} exhibits properties well matched to prefetching under a tight payload budget. It expresses the correction to a quantized weight matrix as the product of two thin dense matrices, so the payload is small and directly controlled by the rank. It is also applied through dense, homogeneous GPU operations, adding negligible latency to the block's computation.
However, a single compensator per layer offers limited scope for exploiting additional second-tier capacity, since increasing its rank also increases transfer volume and can exceed the prefetching window.
This motivates scaling the number of stored compensators rather than their individual rank, while fetching only the selected compensator for each layer and input.

To this end, we propose \fullname~(\name), a post-training framework for input-adaptive low-rank compensation whose compensators reside in secondary-tier storage and are prefetched on demand in local quantized LLM inference.
\name exploits the input dependence of quantization-induced output errors by partitioning the input space through output-error-aligned clustering and fitting one compensator per partition.
A lightweight estimator predicts the next block's partition from the current residual activation so that the selected compensator is prefetched while the current block executes and its transfer stays off the decoding critical path.
The PTQ base weights remain frozen throughout and both the compensators and the partition estimator are fitted on a small calibration set without any fine-tuning of the LLM.

Our contributions are summarized as follows:
\begin{itemize}[leftmargin=1.2em,itemsep=1pt,topsep=2pt]
  \item \textbf{Scaling low-rank compensation for input-adaptive prefetching.}
  To exploit additional second-tier capacity, we explore \emph{\ipcfullname}~(\ipc), a post-training scheme that specializes low-rank corrections to different input partitions without increasing the per-input compensator payload at a fixed rank and precision.
  \item \textbf{Practical realization of \ipc for local LLM inference.}
  We develop \name, combining output-error-aligned clustering, shared block-level partitions, and a lightweight partition estimator based on residual activations to select and prefetch the required compensators by overlapping with block computation.
  \item \textbf{Extensive validation of \name.}
  Across two LLMs quantized to 2 and 3 bits using QuIP\#~\citep{tseng2024quip} and GuidedQuant~\citep{kim2025guidedquant}, \name outperforms prior low-rank compensation methods in most settings at the same rank while using smaller compensator payloads.
  \name delivers an average 6.8 percentage-point zero-shot accuracy gain over each setting's strongest low-rank compensation baseline at 2 bits, with only 2.26\% average decoding latency overhead across discrete-GPU and unified-memory setups.

\end{itemize}

\section{Background}

\subsection{Memory Bottlenecks in Local Inference}

Local LLM inference is decode-dominated and typically runs at single-to-low batch sizes; consequently, inference latency largely depends on the amount of memory traffic required to fetch model parameters and the available memory bandwidth~\citep{frantar2022gptq, lin2024awq}. Key challenges in local LLM inference arise from the hardware limitations of local GPUs. First, compared to data-center accelerators~\citep{h100}, local GPUs provide significantly lower memory bandwidth~\citep{rtx40}, often by an order of magnitude. As a result, LLM execution on local GPUs experiences substantially increased inference latency, which emerges as a primary bottleneck for local LLM usability.
Second, limited GPU memory capacity restricts the size of deployable models, directly constraining achievable model accuracy. When model parameters do not fully reside in GPU memory, inference requires host-to-device transfers, whose bandwidth is another order of magnitude lower than device memory bandwidth~\citep{pcie4}. As a result, streaming large amounts of weights can therefore substantially increase decoding latency, particularly when these transfers cannot be fully overlapped with computation.

\subsection{Quantization for Memory Efficiency}
Quantization is a widely adopted technique for alleviating memory bandwidth and capacity bottlenecks. By reducing numerical precision, it compresses model parameters and lowers the overall memory footprint. Although quantization introduces accuracy degradation, the resulting gains in memory efficiency enable faster inference~\citep{frantar2022gptq, lin2024awq, park2024any, tseng2024quip} and allow the deployment of larger, more accurate models.
While both weights and activations can be quantized, weight-only quantization is particularly well suited to the single-to-low-batch decoding scenario: it reduces the dominant source of memory traffic without introducing activation quantization error~\citep{frantar2022gptq, lin2024awq, kim2023squeezellm}.

Practical on-device LLM deployments must also account for memory used by other applications, as a local LLM shares the device memory with foreground and background applications~\mbox{\citep{yu2026mzcache, microsecond}}.
Consequently, the memory budget available to an LLM can be substantially smaller than the device's nominal capacity.
These constraints further motivate aggressive weight quantization to keep model weights resident in device memory while reserving capacity for other workloads.

To compensate for the errors induced by aggressive quantization, methods such as sparse outlier preservation~\citep{dettmers2023spqr, lee2024owq}, mixed-precision quantization~\citep{llm-mq,huang2024slim,dpllm}, and low-rank compensation~\citep{zeroquant-v2,lqer,qera} were proposed. These methods keep additional higher-fidelity information along with the quantized weights. However, as such data must reside in device memory, the accuracy gains of these methods are constrained by the available capacity. Thus, further accuracy recovery under a fixed device-memory budget requires exploiting memory capacity beyond the GPU.

\begin{figure}[t]
    \centering
     \includegraphics[width=0.85\linewidth,page=4]{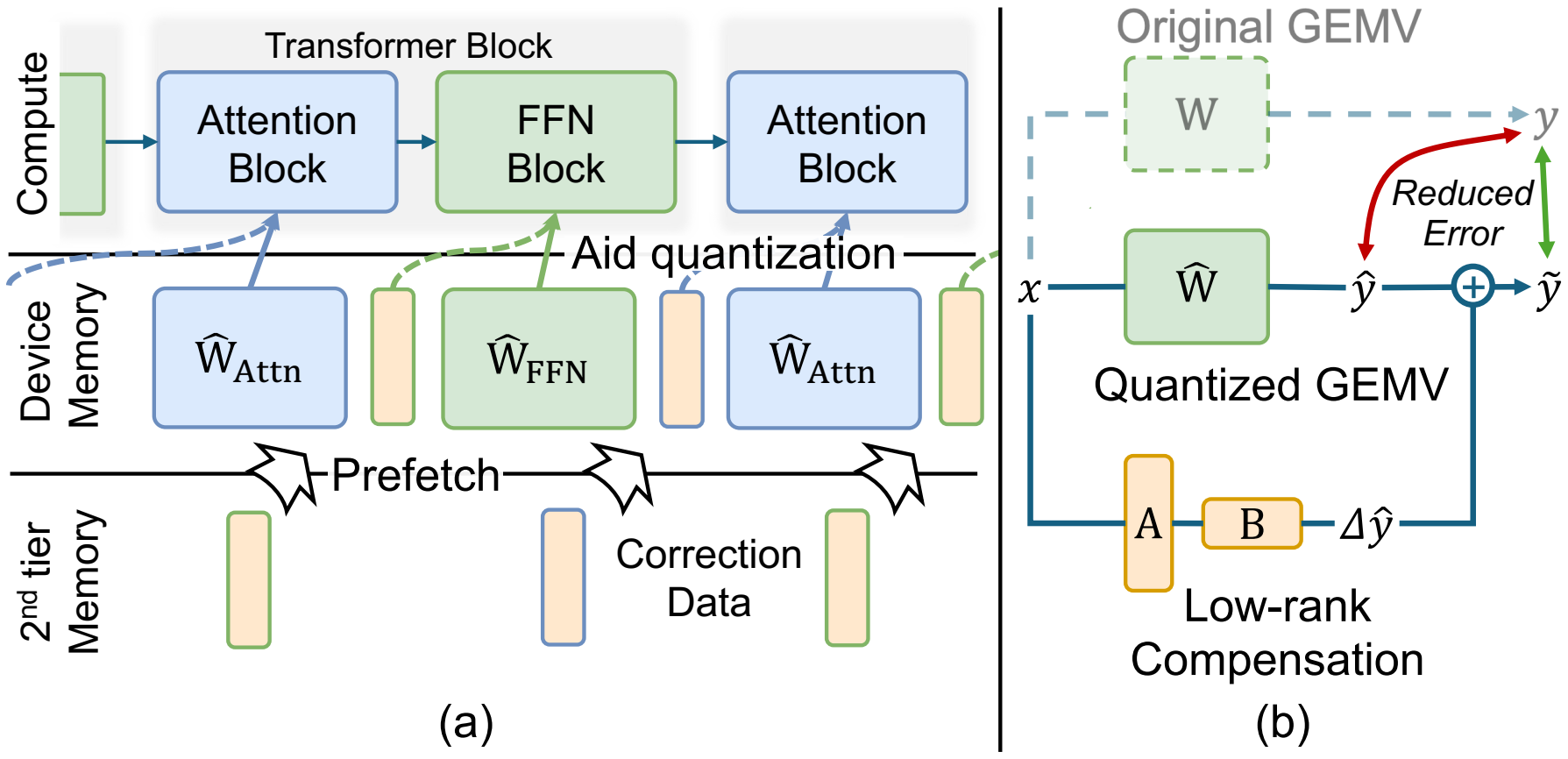}
    \caption{(a) Prefetching correction data in LLMs. (b) Low-rank compensation.}
    \label{fig:bg_moe_arch}
\end{figure}

\subsection{Prefetching Opportunity in LLM}

LLMs execute attention and feed-forward network (FFN) blocks sequentially, providing a natural window to prefetch data for an upcoming block while the current block executes.
When model weights reside in GPU memory, decoding does not require host-to-device weight transfers, leaving PCIe bandwidth available to fetch auxiliary data from a second-tier memory, such as host memory or SSD storage.
For quantized inference, this window can be used to prefetch correction data for the subsequent block during attention execution, helping recover accuracy lost to quantization, as illustrated in Figure~\ref{fig:bg_moe_arch}(a).
Keeping correction data in second-tier memory and buffering only the prefetched portion on the GPU limits the additional GPU memory footprint.

As the decoding latency is dominated by weight fetching memory traffic, the prefetching window can be approximated by the time required to read the current block's quantized weights from GPU memory.
Let $S_{\mathrm{Q}}$ denote the size of the quantized weights of the block in bytes and $BW_{\mathrm{GPU}}$ the GPU memory bandwidth; the window duration is then $T \approx S_{\mathrm{Q}} / BW_{\mathrm{GPU}}$.
The amount of auxiliary data that can be transferred during this window is approximately $S_{\mathrm{aux}} \approx T\cdot BW_{\mathrm{Link}}$, where $BW_{\mathrm{Link}}$ denotes the PCIe transfer bandwidth.
Since PCIe bandwidth is substantially lower than GPU memory bandwidth (e.g., $\sim\!1/17\times$ for RTX 4060), the available transfer budget is only a small fraction of the quantized weight size.
An effective compensation mechanism must therefore provide meaningful error reduction with compact auxiliary data and little additional GPU computation.

\subsection{Low-Rank Compensation}
Low-rank compensation provides a compact and computationally efficient correction by approximating the residual between the original~($\mathbf{W}$) and quantized weights~($\mathbf{\hat{W}}$) as the product of two low-rank factors~($\mathbf{A},\mathbf{B}$).
As illustrated in Figure~\ref{fig:bg_moe_arch}(b), these factors form an additional compensation path~($\Delta\hat{y}=\mathbf{B}\mathbf{A}\vx$) alongside the quantized GEMV path~($\hat{y}=\hat{\mathbf{W}}\vx$) in the linear layer. The compensated result can reduce the output error compared to the quantized GEMV result.

For a sufficiently small rank, these factors require little additional storage, making them suitable for compensation under tight data-transfer budgets.
Low-rank compensation also uses dense matrix operations with regular memory access patterns, allowing efficient GPU execution. 

Existing methods differ in how they formulate the objective function and solve it. ZeroQuant-V2~\citep{zeroquant-v2} applies truncated singular value decomposition (SVD) directly to the weight quantization residual. LQER~\citep{lqer} uses a heuristic activation-based scaling of the residual before SVD to guide low-rank reconstruction, and QERA~\citep{qera} formulates compensation as minimizing the expected layer output error and derives both an exact and approximate solution that accounts for input statistics. 

\section{Scaling counts instead of ranks: Input-partition-wise Compensation}
\label{sec:motiv}

To fully exploit the abundant secondary storage under limited link bandwidth, simply increasing the compensator rank is impractical, as it also increases the per-input transfer volume. A more practical alternative is to scale the number of stored compensators while fetching only one for each input, thereby increasing secondary-storage usage without increasing the transfer volume.

The compensation path $\mathbf{B}\mathbf{A}\vx$ targets the output error $\Delta\mathbf{W}\vx$, which depends not only on the weight residual but also on the input. Accordingly, prior work has shown that accounting for input statistics improves low-rank compensation~\citep{lqer, qera} over approximating the weight residual alone~\citep{zeroquant-v2}. As activation statistics vary across inputs, a compensator fitted to a narrower input region can correct the errors within that region more precisely at the same rank. This provides a natural way to scale the number of compensators: specialize different compensators to different input regions while keeping the per-input compensator payload fixed.

\para{Motivational Intuition}
Consider the weight of a linear layer $\mathbf{W}\in\mathbb{R}^{M\times K}$, calibration data $\mathbf{X} \in\mathbb{R}^{K\times N}$ of $N$ input tokens, and a quantized weight $\mathbf{\hat{W}}\in \mathcal{Q}$, where $\mathcal{Q}\subset \mathbb{R}^{M\times K}$ is the feasible set determined by the quantization scheme and the bitwidth. Then, the layer-wise output error, which is commonly used as a proxy objective for quantization~\citep{frantar2022gptq, tseng2024quip, lin2024awq}, is formulated as:

\vspace{-2mm}
\begin{equation}
\label{eq:output-error-obj}
    \mathcal{L} =
    \lVert \mathbf{W}\mathbf{X} - \mathbf{\hat{W}}\mathbf{X}\rVert_F^2 
     = \lVert \Delta \mathbf{W}\mathbf{X}\rVert_F^2 
    = \mathrm{tr}(\Delta \mathbf{W} \mathbf{H} \Delta \mathbf{W}^{\top})
\end{equation}

where $\Delta \mathbf{W} = \mathbf{W} - \mathbf{\hat{W}}$ and $\mathbf{H} = \mathbf{X}\mathbf{X}^\top$. 

In the context of low-rank compensation, the goal is to find compensators $\mathbf{A}\in\mathbb{R}^{R\times K}$ and $\mathbf{B}\in\mathbb{R}^{M\times R}$ that will minimize the following:

\begin{equation}
\label{eq:output-error-obj}
    \mathcal{L} =
    \lVert \mathbf{W}\mathbf{X} - (\mathbf{\hat{W}}+\mathbf{B}\mathbf{A})\mathbf{X}\rVert_F^2 
     = \lVert \mathbf{R}\mathbf{X}\rVert_F^2 
    = \mathrm{tr}\left(\mathbf{R} \mathbf{H} \mathbf{R}^{\!\top}\right)
\end{equation}

where $\mathbf{R}=\Delta \mathbf{W}-\mathbf{B}\mathbf{A}$.

Suppose that the calibration data $\mathbf{X}$ is partitioned into $\mathbf{X}_1\in\mathbb{R}^{K\times N_1}$ and $\mathbf{X}_2\in\mathbb{R}^{K\times N_2}$, where $N=N_1+N_2$.
Under this partitioning, the Hessian matrix can be decomposed into the sum of the corresponding Hessians:

\vspace{-4mm}
\begin{equation}
    \mathbf{H}=\mathbf{H}_1 + \mathbf{H}_2 = \mathbf{X}_1\mathbf{X}_1^{\top} + \mathbf{X}_2\mathbf{X}_2^{\top}
\end{equation}

If two different sets of compensators $(\mathbf{A}_1,\mathbf{B}_1)$ and $(\mathbf{A}_2,\mathbf{B}_2)$ are optimized for each split, with $\mathbf{R}_1=\Delta \mathbf{W}-\mathbf{B}_1\mathbf{A}_1$ and $\mathbf{R}_2=\Delta \mathbf{W}-\mathbf{B}_2\mathbf{A}_2$, the compensation objective decomposes into Equation~\ref{eq:quant-err}.

\vspace{-4mm}
\begin{equation}\label{eq:quant-err}
\min_{\mathbf{A}_1,\mathbf{B}_1}\!\mathrm{tr}\left(\mathbf{R}_1 \mathbf{H}_1 \mathbf{R}_1^{\top}\right)
+\min_{\mathbf{A}_2,\mathbf{B}_2}\!\mathrm{tr}\left(\mathbf{R}_2 \mathbf{H}_2 \mathbf{R}_2^{\top}\right)
\end{equation}

The objective in Equation~\ref{eq:quant-err} is always less than or equal to the joint objective $\min_{\mathbf{A},\mathbf{B}}\mathcal{L}$, 
since the latter is equivalent to the former but with an additional constraint $(\mathbf{A}_1,\mathbf{B}_1)=(\mathbf{A}_2,\mathbf{B}_2)$.

This result naturally generalizes to cases with finer partitions of the input space, where a unique compensator set is assigned to each partition. As the partitioning becomes finer, the output error is guaranteed to be non-increasing, leading to a monotonic reduction in the overall output error.

\para{Finding Compensator}
Given the Hessian, obtaining each cluster's low-rank compensator can be done analytically.
Since $\mathbf{H}_c$ is positive semi-definite but not necessarily positive definite, a small diagonal damping term $\lambda\mathbf{I}$ is added before computing its Cholesky factorization~\citep{frantar2022gptq, fukaya2020shifted}, i.e., $\mathbf{H}_c + \lambda\mathbf{I}=\mathbf{L}_c\mathbf{L}_c^{\top}$.
We seek rank-$R$ compensators $\mathbf{A}_c\in\mathbb{R}^{R\times K}$ and $\mathbf{B}_c\in\mathbb{R}^{M\times R}$ whose product approximates the quantization residual under this regularized Hessian.
Writing the remaining residual as \mbox{$\mathbf{R}_c=\Delta\mathbf{W}-\mathbf{B}_c\mathbf{A}_c$}, the objective becomes:
\begin{equation}
        \mathcal{L}_c
        = \operatorname{tr}\!\left(
            \mathbf{R}_c\mathbf{L}_c\mathbf{L}_c^{\top}\mathbf{R}_c^{\top}
        \right)
        = \left\|\mathbf{R}_c\mathbf{L}_c\right\|_F^2
        = \left\|\Delta\mathbf{W}\mathbf{L}_c
            - \mathbf{B}_c\mathbf{A}_c\mathbf{L}_c\right\|_F^2.
\end{equation}

Because $\mathbf{L}_c$ is invertible, minimizing this objective is equivalent to finding the best rank-$R$ approximation to $\Delta\mathbf{W}\mathbf{L}_c$ in the Frobenius norm, which can be found by applying singular value decomposition and retaining the $R$ largest singular values and their corresponding singular vectors:

\begin{equation}
    \begin{gathered}
        \Delta\mathbf{W}\mathbf{L}_c
        = \mathbf{U}_c\boldsymbol{\Sigma}_c\mathbf{V}_c^{\top},~
        \mathbf{U}_{c,R}=\mathbf{U}_c[:,:\!R],~
        \boldsymbol{\Sigma}_{c,R}=\boldsymbol{\Sigma}_c[:\!R,:\!R],~
        \mathbf{V}_{c,R}^{\top}=\mathbf{V}_c^{\top}[:\!R,:]\\
        \mathbf{B}_c
        = \mathbf{U}_{c,R}\sqrt{\boldsymbol{\Sigma}_{c,R}},~
        \mathbf{A}_c
        = \sqrt{\boldsymbol{\Sigma}_{c,R}}\mathbf{V}_{c,R~}^{\top}\mathbf{L}_c^{-1}.
    \end{gathered}
\end{equation}

The resulting closed-form solution for the low-rank compensator is equivalent to that derived in QERA~\citep{qera}.

\section{\name: Realizing \ipc for Prefetching in LLM}

\begin{figure}
    \centering
    \includegraphics[width=1.0\linewidth]{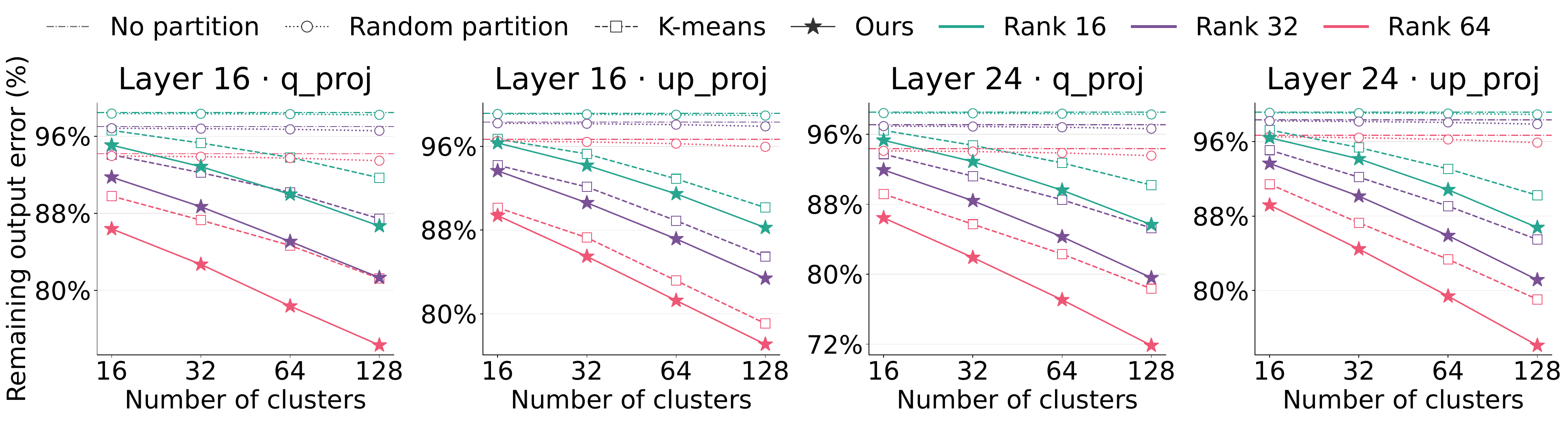}
    \caption{Output error trends for different input partitioning methods. Measured on Llama-3.1-8B-Instruct.}
    \label{fig:kmeans}
\end{figure}

Building on IPC, we design \name, an augmentation framework for quantized LLM inference that realizes input-partition-wise compensation for prefetching. 

Figure~\ref{fig:overview} provides an overview of \name. While additional implementation details are provided in Appendix~\ref{app:misc_detail}, this section focuses on four key challenges in realizing the benefits of IPC. First, the input space must be partitioned so that each partition's compensator meaningfully reduces the output error. Second, the partition associated with each input must be identified at runtime. Third, enabling prefetching requires predicting the partition before the corresponding block begins. Fourth, the partitioning granularity must balance layer-specific specialization with prefetching efficiency. 

\begin{figure}[t]
    \centering
    \includegraphics[width=1.0\linewidth,page=2]{figures/fig-crop.pdf}
    \caption{Overview of \name.}
    \label{fig:overview}
\end{figure}

\subsection{Output-Error-Aligned Clustering} 
Although the preceding analysis of Section~\ref{sec:motiv} shows that partitioning cannot increase the optimal output error, the magnitude of the improvement depends on how the input space is partitioned.
In particular, when the cluster Hessian $\mathbf{H}_c$ has a similar structure to the global Hessian $\mathbf{H}$, the resulting low-rank corrections tend to resemble the shared correction, yielding limited gains.
Effective partitioning therefore requires clusters with distinct activation statistics that allow their compensators to specialize.

To align input partitioning with the output-error objective, we adopt a Lloyd-style procedure that alternates between cluster assignment and compensator optimization.
Unlike standard $K$-means, which assigns inputs based on their Euclidean distance or cosine similarity to cluster centroids, our procedure assigns each input vector to the cluster whose compensator yields the lowest output error for that input.
The update step then recomputes each cluster's Hessian from its assigned inputs and re-fits the corresponding low-rank compensator, replacing the centroid update in standard $K$-means.

Figure~\ref{fig:kmeans} compares how the output error decreases with increasing cluster counts under different partitioning methods.
Random partitioning reduces the output error, which is consistent with the preceding analysis, but yields only marginal gains.
$K$-means generally achieves lower error than random partitioning, indicating the importance of considering input characteristics when forming partitions.
At the same compensator rank and number of partitions, our method can further lower the error than $K$-means, highlighting the benefit of aligning partitioning directly with the output-error objective.
The detailed algorithm of the clustering process is in Appendix~\ref{app:alg}.

\subsection{Partition Estimator}

Unlike standard $K$-means, our partitioning procedure assigns inputs according to the output error of each partition's compensator, rather than their distance to a centroid.
Consequently, the resulting partitions are not characterized by centroids that can directly determine partition membership at runtime.
We therefore fit a lightweight partition estimator to predict the partition associated with each input.

The estimator is a two-layer MLP, trained using the partition assignments obtained during clustering.
For an input vector $\vx$, it produces a probability distribution over partitions:
\begin{equation}
    \mathbf{p}(\bm{x})
    = \operatorname{softmax}\!\left(
        \mathbf{W}_2\operatorname{SiLU}(\mathbf{W}_1\bm{x})
    \right),
\end{equation}
where $\mathbf{W}_1$ and $\mathbf{W}_2$ are the learned weight matrices.
At runtime, we select the partition with the highest predicted probability and apply its corresponding compensator.
For Llama-3.1-8B, the hidden dimension for the estimator is 128, adding a storage overhead equivalent to 0.08 bits per model parameter.

\begin{wraptable}{r}{0.4\textwidth}
    \vspace{0mm}
    \centering
    \caption{Top-1 partition assignment accuracy (\%) for 128 clusters. Measured using Llama-3.1-8B-Instruct.}
    \label{tab:estimator_acc}
    \small
    \begin{tabular}{lcc}
        \toprule
        Linear & \makecell{Trained\\estimator} & \makecell{Input\\centroid} \\
        \midrule
        L0 \texttt{q\_proj}  & 71.0 & 66.7 \\
        L0 \texttt{up\_proj} & 82.5 & 64.2 \\
        L16 \texttt{q\_proj}  & 66.9 & 46.2 \\
        L16 \texttt{up\_proj} & 74.4 & 58.5 \\
        \bottomrule
    \end{tabular}
    \vspace{-12mm}
\end{wraptable}

Table~\ref{tab:estimator_acc} compares the top-1 partition assignment accuracy of the trained estimator with that of input centroid-based assignment for the output error-based partitions.
The trained estimator significantly improves on the centroid-based assignment, allowing \name to realize the potential of \ipc.

\subsection{Prefetching Scheme}

To make \ipc practical under limited GPU memory, \name stores partition-specific compensators in high-capacity secondary memory and prefetches them into GPU memory before use.
Therefore, prefetching must overlap with the current computation, but the hidden state needed for identifying the next block's input partition is not yet available while the current block is executing.
Thus, \name must predict the partition early enough to initiate the corresponding transfer.

To do so, \name uses the residual available before the current block as a proxy for the next block's input.
This approximation is motivated by the observation that residual connections in Transformers allow hidden states to change gradually across sublayers~\citep{dejavu, infinigen}.
\name feeds this pre-block residual to the next block's partition estimator and prefetches the compensators associated with the predicted partition while the current block executes.

\subsection{Clustering Granularity}
Learning separate partitions and estimators for individual linear layers would allow finer-grained specialization, but each estimator would require the input activation of its corresponding layer.
For later projections within an Attention/FFN block~(e.g., O and Down projections), the corresponding intermediate activations become available only after earlier operations in the block have executed.
We therefore form shared partitions at the Attention/FFN block level, so that a single prediction from this residual identifies the compensators needed throughout the next block.
Each partition comprises one compensator per linear layer, allowing the entire set to be selected for prefetching while the current block executes.

During clustering, we fit these compensators together under shared block-level partition assignments, using the sum of the normalized mean squared errors (NMSEs) across the block's linear layers as the clustering objective.
Let $\sL$ denote the set of linear layers in a block and $C$ the number of partitions.
For linear layer $\ell$, let $\mathbf{X}_{\ell}$ contain all calibration inputs and $\mathbf{X}_{\ell,c}$ contain those assigned to partition $c$ under the shared block-level assignments.
With $\Delta\mathbf{W}_{\ell}=\mathbf{W}_{\ell}-\hat{\mathbf{W}}_{\ell}$ and partition-specific compensator $\mathbf{B}_{\ell,c}\mathbf{A}_{\ell,c}$, we minimize
\begin{equation}
    \label{eq:block-clustering-objective}
        \mathcal{L}_{\mathrm{cluster}}
        = \sum_{\ell\in\sL} \operatorname{NMSE}_{\ell}
        = \sum_{\ell\in\sL}\sum_{c=1}^{C}
        \frac{\left\|(\Delta\mathbf{W}_{\ell}
        -\mathbf{B}_{\ell,c}\mathbf{A}_{\ell,c})
        \mathbf{X}_{\ell,c}\right\|_F^2}
        {\left\|\mathbf{W}_{\ell}\mathbf{X}_{\ell}\right\|_F^2}.
\end{equation}
Each layer's error is normalized by its full-precision output energy over the calibration data, which balances the scale of each layer.
The assignment step selects the partition that minimizes $\mathcal{L}_{\mathrm{cluster}}$, and given these assignments, each linear layer's compensator is fitted independently using that layer's own Hessian matrix computed from the inputs assigned to the partition.

\section{Evaluation}

\para{Models and Quantization} We use Llama-3.1-8B-Instruct~\citep{llama3.1} and Qwen3-4B-Instruct-2507~\citep{qwen3technicalreport} as the base LLMs. We apply 2- and 3-bit quantization to the models using the state-of-the-art weight-only quantization methods: QuIP\#~\citep{tseng2024quip} and GuidedQuant~\citep{kim2025guidedquant}. For calibration, we sample 1,024 sequences of 4,096 tokens each from RedPajama~\citep{together2023redpajama}. Sensitivity studies using different calibration sets are in Appendix~\ref{app:calset}. 

\begin{table}[t]
\centering
\footnotesize
\setlength{\tabcolsep}{2.5pt}
\renewcommand{\arraystretch}{1.12}
\caption{Performance evaluation of \name: perplexity and downstream tasks. ZeroQuant-V2, LQER, and QERA are 16-bit in all ranks, while 32-rank Ours is 8-bit and 64-rank Ours is 4-bit.}
\begin{tikzpicture}[remember picture]
\node[inner sep=0pt, outer sep=0pt] (pp-table) {%
\begin{tabular}{@{}ccc*{12}{r}@{}}
\toprule
\multirow{2}{*}[-5pt]{\textbf{Bits}} &
\multirow{2}{*}[-5pt]{\makecell[c]{\textbf{Quant.}\\\textbf{Method}}} &
\multirow{2}{*}[-5pt]{\makecell[c]{\textbf{LRC}\\\textbf{Method}}} &
\multicolumn{6}{@{\tikz[remember picture,overlay]{\coordinate (pp-lrc-boundary);}\hspace{\tabcolsep}}c@{\hspace{\tabcolsep}\tikz[remember picture,overlay]{\coordinate (pp-model-boundary);}}}{\textbf{Llama-3.1-8B-Instruct}} &
\multicolumn{6}{c}{\textbf{Qwen3-4B-Instruct-2507}} \\
\cmidrule(lr){4-9} \cmidrule(l){10-15}
& & & \multicolumn{2}{c}{Wiki($\downarrow$)} & \multicolumn{2}{c}{C4($\downarrow$)} & \multicolumn{2}{c}{\makecell[c]{Avg.\\0-Shot}\,($\uparrow$)}
      & \multicolumn{2}{c}{Wiki($\downarrow$)} & \multicolumn{2}{c}{C4($\downarrow$)} & \multicolumn{2}{c}{\makecell[c]{Avg.\\0-Shot}\,($\uparrow$)} \\
\cmidrule(lr){4-5} \cmidrule(lr){6-7} \cmidrule(lr){8-9} \cmidrule(lr){10-11} \cmidrule(lr){12-13} \cmidrule(l){14-15}
\multicolumn{3}{r}{\textit{Rank}} & \multicolumn{1}{c}{32} & \multicolumn{1}{c}{64} & \multicolumn{1}{c}{32} & \multicolumn{1}{c}{64} & \multicolumn{1}{c}{32} & \multicolumn{1}{c}{64} & \multicolumn{1}{c}{32} & \multicolumn{1}{c}{64} & \multicolumn{1}{c}{32} & \multicolumn{1}{c}{64} & \multicolumn{1}{c}{32} & \multicolumn{1}{c}{64} \\
\midrule
16 & -- & -- & \multicolumn{2}{c}{7.22} & \multicolumn{2}{c}{11.48} & \multicolumn{2}{c}{74.0} & \multicolumn{2}{c}{10.06} & \multicolumn{2}{c}{17.20} & \multicolumn{2}{c}{75.7} \\
\midrule
\multirow{10}{*}{2} & \multirow{5}{*}{\makecell[c]{Guided\\Quant}} & -- & \multicolumn{2}{c}{40.01} & \multicolumn{2}{c}{44.60} & \multicolumn{2}{c}{44.1} & \multicolumn{2}{c}{51.31} & \multicolumn{2}{c}{42.53} & \multicolumn{2}{c}{32.5} \\
\cmidrule(l){3-15}
 &  & ZQ-V2 & 29.59 & 25.91 & 36.83 & 34.78 & 49.5 & 52.7 & 40.98 & 34.30 & 37.07 & 33.97 & 38.0 & 41.1 \\
 &  & LQER & 31.27 & 25.76 & 37.96 & 35.98 & 48.5 & 49.5 & 43.50 & 37.06 & 37.73 & 34.24 & 39.0 & 39.7 \\
 &  & QERA & 29.33 & 24.73 & 36.09 & 33.66 & 50.5 & 52.8 & 40.08 & 32.51 & 35.82 & 32.57 & 39.7 & 43.8 \\
 &  & Ours & \textbf{26.75} & \textbf{22.54} & \textbf{29.07} & \textbf{26.33} & \textbf{52.0} & \textbf{53.2} & \textbf{37.17} & \textbf{32.22} & \textbf{28.64} & \textbf{26.45} & \textbf{46.7} & \textbf{49.3} \\
\cmidrule(l){2-15}
 & \multirow{5}{*}{QuIP\#} & -- & \multicolumn{2}{c}{13.45} & \multicolumn{2}{c}{22.09} & \multicolumn{2}{c}{42.4} & \multicolumn{2}{c}{14.24} & \multicolumn{2}{c}{22.59} & \multicolumn{2}{c}{59.4} \\
\cmidrule(l){3-15}
 &  & ZQ-V2 & 13.31 & 13.20 & 21.83 & 21.59 & 43.1 & 44.0 & 13.93 & 13.73 & 22.16 & 21.92 & 59.9 & 59.7 \\
 &  & LQER & 13.39 & 13.28 & 21.95 & 21.74 & 43.0 & 44.1 & 13.02 & 12.97 & 20.97 & 20.88 & 61.3 & 62.5 \\
 &  & QERA & 13.30 & 13.13 & 21.86 & 21.64 & 42.2 & 43.5 & 13.87 & 13.54 & 22.27 & 21.89 & 61.1 & 62.0 \\
 &  & Ours & \textbf{10.60} & \textbf{10.29} & \textbf{17.56} & \textbf{17.04} & \textbf{59.4} & \textbf{60.4} & \textbf{12.48} & \textbf{12.21} & \textbf{20.29} & \textbf{19.96} & \textbf{64.9} & \textbf{66.2} \\
\midrule
\multirow{10}{*}{3} & \multirow{5}{*}{\makecell[c]{Guided\\Quant}} & -- & \multicolumn{2}{c}{8.52} & \multicolumn{2}{c}{14.09} & \multicolumn{2}{c}{71.2} & \multicolumn{2}{c}{12.25} & \multicolumn{2}{c}{19.10} & \multicolumn{2}{c}{61.0} \\
\cmidrule(l){3-15}
 &  & ZQ-V2 & 8.42 & 8.37 & 13.94 & 13.83 & 71.5 & 71.8 & \textbf{11.83} & 11.59 & 18.96 & 18.86 & 63.7 & 67.5 \\
 &  & LQER & 8.43 & 8.36 & 13.94 & 13.84 & 71.5 & 71.5 & 12.02 & 11.74 & 18.96 & 18.86 & 67.2 & 66.3 \\
 &  & QERA & 8.40 & 8.33 & 13.92 & 13.82 & 71.3 & 71.5 & \textbf{11.83} & \textbf{11.51} & 18.95 & 18.86 & 67.4 & 66.3 \\
 &  & Ours & \textbf{8.34} & \textbf{8.25} & \textbf{13.76} & \textbf{13.64} & \textbf{72.0} & \textbf{72.0} & 11.94 & 11.78 & \textbf{18.79} & \textbf{18.77} & \textbf{68.7} & \textbf{69.6} \\
\cmidrule(l){2-15}
 & \multirow{5}{*}{QuIP\#} & -- & \multicolumn{2}{c}{8.24} & \multicolumn{2}{c}{13.67} & \multicolumn{2}{c}{70.9} & \multicolumn{2}{c}{10.92} & \multicolumn{2}{c}{18.40} & \multicolumn{2}{c}{71.8} \\
\cmidrule(l){3-15}
 &  & ZQ-V2 & 8.24 & 8.23 & 13.63 & 13.60 & 70.5 & 70.9 & 10.95 & 10.91 & 18.36 & 18.28 & 71.6 & 71.9 \\
 &  & LQER & 8.24 & 8.23 & 13.65 & 13.62 & 70.6 & 70.6 & 10.79 & 10.80 & 18.23 & 18.18 & 72.3 & 72.4 \\
 &  & QERA & 8.23 & 8.22 & 13.64 & 13.62 & 70.7 & 70.8 & 10.96 & 10.98 & 18.41 & 18.42 & 71.6 & 71.8 \\
 &  & Ours & \textbf{7.96} & \textbf{7.93} & \textbf{13.09} & \textbf{13.03} & \textbf{71.5} & \textbf{71.4} & \textbf{10.67} & \textbf{10.62} & \textbf{18.02} & \textbf{17.95} & \textbf{72.6} & \textbf{72.7} \\
\bottomrule
\end{tabular}%
};
\draw[line width=\arrayrulewidth]
  (pp-lrc-boundary |- pp-table.north) --
  (pp-lrc-boundary |- pp-table.south);
\draw[line width=\arrayrulewidth]
  (pp-model-boundary |- pp-table.north) --
  (pp-model-boundary |- pp-table.south);
\end{tikzpicture}
\label{tab:pp}
\end{table}

\para{Baseline Methods}
Under the same model and quantization configurations, we compare \name against prior low-rank compensation methods: ZeroQuant-V2~\citep{zeroquant-v2}, LQER~\mbox{\citep{lqer}}, and QERA~\citep{qera}. The baseline low-rank compensators are not quantized and use the original 16-bit representation.
Among the baselines, QERA also serves as the single-compensator counterpart to \name, as the closed-form solution for the output error-minimizing low-rank compensator is identical.

\para{\name Configuration}
For this evaluation section, \name is set to optimize 128 clusters per block. To accommodate \name's prefetching scheme, unlike the baselines, 8-bit symmetric quantization is applied for the 32-rank version of \name, while 4-bit OPTQ quantization is applied for the 64-rank version.
The secondary memory usage for this setup is available in Appendix~\ref{app:host_mem}, while the offline preparation cost is reported in Appendix~\ref{app:prep_cost}. Experiments using different cluster counts are in Appendix~\ref{app:cluster_count}.

\para{Memory Overhead}
For Llama-3.1-8B-Instruct, the estimator memory overhead of \name is 0.078 bits-per-weight. As \name keeps only one pair of compensator buffers and reuses it, the compensator buffer overhead is 0.003 bpw. Therefore, the overall memory overhead of \name is 0.081 bpw, which adds 67 MiB of PyTorch-allocated peak memory during the decoding phase. Meanwhile, the baseline methods have all compensators on the GPU memory, requiring an additional 0.384 bpw, or 317 MiB of additional peak memory, for the 64-rank case.

\subsection{Accuracy Evaluation of \name}
\label{sub-sec:acceval_ipc}

\para{Methodology} We evaluate the performance gains of \name in perplexity and downstream accuracy, under fixed transferred rank sizes.
We first measure the perplexity on two datasets: WikiText2~\citep{wiki} and C4~\citep{c4}. 
We then measure zero-shot accuracy on ARC~\citep{clark2018think}, OpenBookQA~\citep{openbookqa}, MMLU~\citep{hendryckstest2021},  LAMBADA~\citep{paperno2016lambada}, and report the average accuracy. Detailed information on the evaluation setup is provided in Appendix~\ref{app:eval_details}.

\para{Results}
Table~\ref{tab:pp} compares perplexity and average zero-shot accuracy at compensation ranks of 32 and 64.
At the same rank, \name achieves the best results in the majority of the evaluated configurations. 
The gains are particularly pronounced under 2-bit quantization, with an average zero-shot accuracy gain of 6.8 percentage points.
At 3 bits, the improvements are reduced due to the smaller headroom left by the base quantization methods.
Yet, \name retains the best C4 perplexity and average zero-shot accuracy in these configurations. 

\subsection{Latency Evaluation}
\label{sub-sec:lateval}

\para{Methodology} 
We implement \name on top of gpt-fast~\citep{meta-pytorch-gpt-fast}, a highly optimized local LLM inference codebase utilizing CUDA graphs.
We evaluate the decoding throughput overhead of \name on two setups: a discrete GPU setup with RTX 4060~(8GB) and a unified memory system setup with Jetson Orin NX Super~(8GB). The former setup fetches the low-rank compensators from the host memory, while the latter setup fetches directly from SSD storage.
We set the decoding length to 4096 tokens and measure the time per output token~(TPOT) for each setup. We compare the measured TPOT against a baseline configuration where a single set of low-rank compensators is resident in the device memory, with no cluster selection methods enabled.

\begin{table}[t]
\centering
\footnotesize
\setlength{\tabcolsep}{4pt}
\renewcommand{\arraystretch}{1.10}
\caption{Time per output token (TPOT) on Llama-3.1-8B-Instruct with 2-bit GuidedQuant and QuIP\#. Rank 32 and Rank 64 use 8-bit and 4-bit compensators, respectively.}
\label{tab:latency}

\begin{tikzpicture}[remember picture]
\node[inner sep=0pt, outer sep=0pt] (latency-table) {%
\begin{tabular}{@{}cc*{6}{c}@{}}
\toprule
\multicolumn{2}{@{}c}{\multirow{2}{*}{\textbf{Config}}} &
\multicolumn{3}{@{\tikz[remember picture,overlay]{\coordinate (latency-config-boundary);}\hspace{\tabcolsep}}c@{\hspace{\tabcolsep}\tikz[remember picture,overlay]{\coordinate (latency-device-boundary);}}}{\textbf{RTX 4060 + Host Memory}} &
\multicolumn{3}{c}{\textbf{Jetson Orin NX + SSD}} \\
\cmidrule(lr){3-5} \cmidrule(lr){6-8}
 & & \makecell[c]{\textbf{GPU }\textbf{Resident}} & \textbf{Host Prefetch} & \textbf{Overhead}
 & \makecell[c]{\textbf{GPU }\textbf{Resident}} & \textbf{SSD Prefetch} & \textbf{Overhead} \\
\midrule
\multirow{3}{*}{\makecell[c]{Guided\\Quant}} & \textbf{Rank} & \multicolumn{3}{c}{Uncompensated TPOT: $36.70$~ms}
 & \multicolumn{3}{c}{Uncompensated TPOT: $150.94$~ms} \\
\cmidrule(lr){2-2} \cmidrule(lr){3-5} \cmidrule(lr){6-8}
 & 32 & 37.67~ms & 38.60~ms & 2.47\% & 153.36~ms & 156.50~ms & 2.05\% \\
 & 64 & 37.95~ms & 38.89~ms & 2.48\% & 154.40~ms & 157.71~ms & 2.14\% \\
\midrule
\multirow{3}{*}{QuIP\#} & \textbf{Rank} & \multicolumn{3}{c}{Uncompensated TPOT: $40.11$~ms}
 & \multicolumn{3}{c}{Uncompensated TPOT: $162.23$~ms} \\
\cmidrule(lr){2-2} \cmidrule(lr){3-5} \cmidrule(lr){6-8}
 & 32 & 41.13~ms & 42.05~ms & 2.24\% & 166.11~ms & 169.15~ms & 1.83\% \\
 & 64 & 41.43~ms & 42.35~ms & 2.22\% & 166.90~ms & 171.36~ms & 2.67\% \\
\bottomrule
\end{tabular}%
};
\draw[line width=\arrayrulewidth]
  (latency-config-boundary |- latency-table.north) --
  (latency-config-boundary |- latency-table.south);
\draw[line width=\arrayrulewidth]
  (latency-device-boundary |- latency-table.north) --
  (latency-device-boundary |- latency-table.south);
\end{tikzpicture}

\end{table}

\para{Results}
Table~\ref{tab:latency} compares the decoding TPOT of \name against device-resident low-rank compensation.
AquaPIC adds only 2.26\% prefetching overhead relative to the device-resident low-rank compensation, and results in 4.96\% total overhead over the uncompensated quantized baseline.
This indicates that \name successfully overlapped the compensation prefetching with the computation, with only the minimal estimator overheads being visible in both the discrete GPU and unified memory setups.

\begin{wraptable}{r}{0.38\textwidth}
\vspace{-16mm}
\centering
\footnotesize
\setlength{\tabcolsep}{2.5pt}
\renewcommand{\arraystretch}{1.12}
\caption{Ablation study using Qwen3-4B-Instruct-2507 with 2-bit QuIP\#.}
\label{tab:pp_ablation}
\begin{tabular*}{\linewidth}{@{\extracolsep{\fill}}lrrrr@{}}
\toprule
\textbf{Variant} & \multicolumn{2}{c}{\textbf{Wiki}} & \multicolumn{2}{c}{\textbf{C4}} \\
\cmidrule(lr){2-3} \cmidrule(l){4-5}
\multicolumn{1}{r}{\textit{Rank}} & \multicolumn{1}{c}{32} & \multicolumn{1}{c}{64} & \multicolumn{1}{c}{32} & \multicolumn{1}{c}{64} \\
\midrule
Oracle & 12.46 & 12.19 & 20.16 & 19.83 \\
$+$ Estimator & 12.51 & 12.22 & 20.23 & 19.90 \\
$~~+$ Prefetch & 12.48 & 12.21 & 20.29 & 19.98 \\
$~~~~+$ Quant. & 12.48 & 12.21 & 20.29 & 19.96 \\
\bottomrule
\end{tabular*}
\vspace{-4mm}
\end{wraptable}

\subsection{Ablation Study}

To assess the impact of the approximation techniques in \name, we conduct an ablation study using Qwen3-4B-Instruct-2507 with 2-bit QuIP\#.
Table~\ref{tab:pp_ablation} reports the perplexity changes as we successively introduce the estimator, prefetching, and compensator quantization.
The oracle routes each input to the compensator that minimizes the output error.
The estimator and prefetching yield modest deviations from oracle perplexity as expected, while compensator quantization has a negligible effect. Overall, the approximation techniques retain most of the gains of \ipc, while enabling efficient prefetching with low overhead.

\section{Conclusion}

We present \name, a framework that boosts aggressively quantized LLMs for local inference using input-partition-wise low-rank compensation.
Output-error-aligned clustering, lightweight partition estimation, and residual-based prefetching enable specialized compensators to be fetched from second-tier memory within a fixed transfer budget.
Across the evaluated models and quantization methods, \name improves perplexity and zero-shot accuracy over prior low-rank compensation methods in most configurations, with minimal latency overheads.

\subsection*{AI use statement}

In this work, we used generative AI tools to implement methods.
We have not used generative AI tools to generate synthetic data sets, help develop theoretical models or conceptual frameworks, formulate mathematical claims, provide critical ingredients for proving mathematical claims, assist in the writing of proofs, propose or refine hypotheses, design or provide feedback on research methodology or experiments, assist with translation, clean and reformat dataset, support qualitative and thematic data analysis, or interpret results.
Additionally, we used generative AI tools to create or edit software code, draft parts of a research paper, edit a research paper to improve readability, and propose a title or keywords for a research paper. 
We have reviewed all AI-assisted work. LLM-generated code was verified and tested for correctness
by the authors. 
We take responsibility for the final content of this work, including text, claims or artifacts produced with the aid of generative AI.

\bibliography{iclr2027_conference}
\bibliographystyle{iclr2027_conference}

\appendix

\section{Further Details of \name}
\label{app:misc_detail}
\para{Pre-clustering Procedure} 
Before running the Lloyd-style procedure that minimizes the output error, we initialize the input partitions using $K$-means clustering.
We first project the calibration input vectors into a 64-dimensional space using a random projection matrix whose entries are sampled from a Gaussian distribution, and then perform $K$-means in this projected space.
The resulting assignments initialize the subsequent output-error-based clustering procedure.
The projection is used only for this initialization; compensator optimization uses the original input vectors.

\para{Fallback Compensator}
For a configuration with $C$ low-rank compensators, we optimize $C-1$ partition-specific compensators and reserve one as a shared fallback compensator.
The fallback compensator is constructed using all calibration inputs and remains fixed throughout clustering, while the partition-specific compensators are updated using their assigned inputs.
All $C$ compensators are candidates during the output-error-based assignment step.
This design is motivated by our observation that inputs near partition boundaries not only benefit less from specialized compensators themselves, but can also perturb the cluster Hessian and reduce the gains for other inputs in the same cluster. The shared fallback compensator provides an alternative for such inputs.

\para{Estimator Training Details}
After clustering, we evaluate each calibration input using the compensators of every partition.
Let $e_{i,c}$ denote the aggregate output error for input $i$ under partition $c$, computed as the sum of the linear-layer NMSEs described above.
We convert these errors into a soft target distribution for training the partition estimator:
\begin{equation}
    q_{i,c}
    = \frac{\exp(-e_{i,c}/T)}{\sum_{j=1}^{C}\exp(-e_{i,j}/T)},
    \qquad c\in\{1,\ldots,C\},
\end{equation}
where $T>0$ is the softmax temperature.
This distribution assigns higher probability to partitions with lower output error, with smaller temperatures concentrating the probability mass on the lowest-error partitions.
We train the estimator to predict this distribution, allowing the supervision to reflect the relative compensation quality of all partitions.

\para{Reducing SVD cost}
As the target rank of each compensator is substantially smaller than the dimensions of the corresponding weight matrix, we use randomized SVD~\citep{halko2011finding} to reduce the computational cost of the repeated decompositions required during compensator optimization.
Empirically, we observe negligible differences in compensation quality compared with using standard SVD.

\para{Early Exiting} 
As clustering progresses, the reduction in output error per iteration tends to diminish.
To avoid unnecessary iterations, \name monitors the fraction of calibration tokens whose partition assignments change relative to the previous iteration and terminates clustering when this fraction falls below a predefined threshold.

\section{Evaluation Details}
\label{app:eval_details}
\subsection{Dataset Setup Details}
For the calibration set, the RedPajama dataset is sampled and tokenized until the number of samples equals 1024. A text from the corpus is randomly sampled, and 4096 tokens from the text sample are concatenated to the calibration set. The text sample is discarded if it has fewer than 4096 tokens. 

For perplexity measurement, we follow the methodology of Any-Precision LLM~\citep{park2024any}. Specifically, the dataset text is concatenated and chunked into sizes of 2048. For downstream zero-shot tasks, the \texttt{lm-evaluation-harness}~\citep{eval-harness} framework is used with the chat format, as instruction-finetuned models are used for evaluation. For evaluating \name, the input sequences are interpreted as teacher-forced decoding phases. For the ARC dataset, the \texttt{arc\_challenge\_chat} variant with a slightly modified chat format is used. The format is as follows: "Given the following question and four candidate answers (A, B, C and D), choose the best answer. {\textbackslash}nQuestion: \{Question\}{\textbackslash}nA. \{Choice A\}{\textbackslash}nB. \{Choice B\}{\textbackslash}nC. \{Choice C\}{\textbackslash}nD. \{Choice D\}{\textbackslash}n{\textbackslash}nAnswer:  The best answer is." For OpenbookQA and MMLU, the same format as ARC is used with minimal changes. For LAMBADA, the default settings are used.

\subsection{Documentation of Evaluation Data}
\para{Detailed Information of Data}
Detailed information about the models and datasets used in the evaluation is as follows:
\begin{itemize}
    \item Models
    \begin{itemize}
        \item Qwen3-4B-Instruct-2507~\citep{qwen3technicalreport}: Multilingual causal LM trained on a 36T-token corpus spanning 119 languages and domains, including code, STEM, reasoning, books, multilingual, and synthetic data.
        \item Llama-3.1-8B-Instruct~\citep{llama3.1}: Multilingual causal LM trained on a 15T-token corpus which mixes public online data.
    \end{itemize}
    \item Datasets
    \begin{itemize}
        \item WikiText-2~\citep{wiki}: English LM benchmark drawn from verified Wikipedia articles.
        \item C4~\citep{c4}: Cleaned version of web crawl dataset of Common Crawl. The English variant is used.
        \item RedPajama~\citep{together2023redpajama}: Primarily English text generation dataset sourced from Common Crawl, C4, GitHub, arXiv, Wikipedia and StackExchange.
        \item ARC~\citep{clark2018think}: English grade-school multiple-choice science QA benchmark.
        \item OpenBookQA~\citep{openbookqa}: English multiple-choice science QA benchmark for multi-step reasoning with open-book facts and commonsense knowledge.
        \item MMLU~\citep{hendryckstest2021}: English multiple-choice benchmark spanning knowledge and reasoning subjects across the social sciences, humanities, law, STEM, and other domains.
        \item LAMBADA~\citep{paperno2016lambada}: English word prediction benchmark extracted from BookCorpus.
    \end{itemize}
    
\end{itemize}

\para{License and Terms of Use} 
The license and terms of use for the models and datasets used in the evaluations are as follows:
\begin{itemize}
    \item Models
    \begin{itemize}
        \item Qwen3-4B-Instruct-2507~\citep{qwen3technicalreport}: Apache-2.0
        \item Llama-3.1-8B-Instruct~\citep{llama3.1}: Llama 3.1 Community License
    \end{itemize}
    \item Datasets
    \begin{itemize}
        \item WikiText-2~\citep{wiki}: CC BY-SA 4.0
        \item C4~\citep{c4}: ODC-BY
        \item RedPajama~\citep{together2023redpajama}: Composition of Common Crawl Foundation Terms of Use~\citep{common-crawl}, C4 License~(ODC-BY), GitHub License~(MIT, BSD, Apache), ArXiV Terms of Use~\citep{arxiv}, Wikipedia Dataset License(GFDL, CC BY-SA 3.0), and StackExchange License~(CC-BY-SA 4.0)
        \item ARC~\citep{clark2018think}: CC BY-SA 4.0
        \item OpenBookQA~\citep{openbookqa}: Unknown
        \item MMLU~\citep{hendryckstest2021}: MIT
        \item LAMBADA~\citep{paperno2016lambada}: CC BY 4.0
    \end{itemize}
\end{itemize}

\subsection{Configuration for \name}
The detailed configuration for \name used in the evaluations can be found in Table~\ref{tab:app-hyper}.

\begin{table}[h!]
\centering
\footnotesize
\setlength{\tabcolsep}{8pt}

\renewcommand{\arraystretch}{1.05}
\caption{Configuration parameters for \name}
\begin{tabular}{cc}
\toprule
\textbf{Configuration Parameter} &
\textbf{Value} \\
\midrule
Lloyd-style Iteration Count & 5 \\
Ratio of Tokens with Changed Clusters for Early Stopping & 1\% \\
Estimator Hidden Dimension & 128 \\
Softmax Temperature for Estimator Training & 0.01 \\
Estimator Dropout Ratio & 0.3 \\
Estimator Training Learning Rate & $3\times10^{-3}$ \\
Estimator Training Weight Decay Rate & $10^{-4}$ \\
Estimator Training Epoch & 5 \\
Damping Ratio for Hessian & 0.01 \\
Rank Overestimation for Randomized SVD & 32 \\
Iterations for Randomized SVD & 4 \\
\bottomrule
\end{tabular} %
\label{tab:app-hyper}
\end{table}

\subsection{Secondary Memory Usage}
\label{app:host_mem}

\name assumes access to ample second-tier memory and therefore uses more storage than prior low-rank compensation methods to accommodate cluster-specific compensation matrices.
Table~\ref{tab:app-hostmem} reports the secondary memory footprint with 128 clusters across different compensation ranks and compensator precisions.
These figures account for secondary memory usage only and are separate from device memory consumption. 

\begin{table}[h!]
\centering
\footnotesize
\setlength{\tabcolsep}{8pt}
\renewcommand{\arraystretch}{1.05}
\caption{Secondary memory usage of \name with 128 clusters at different compensation ranks and compensator precisions.}
\begin{tabular}{ccrrr}
\toprule
\textbf{Model} & \textbf{Rank} & \textbf{16-bit} & \textbf{8-bit} & \textbf{4-bit} \\
\midrule
\multirow{2}{*}{Llama-3.1-8B-Instruct} & 64 & 41GiB & 21GiB & 11GiB \\
 & 32 & 21GiB & 11GiB & 6GiB \\
\midrule
\multirow{2}{*}{Qwen3-4B-Instruct-2507} & 64 & 32GiB & 17GiB & 9GiB \\
 & 32 & 16GiB & 9GiB & 5GiB \\
\bottomrule
\end{tabular}

\label{tab:app-hostmem}
\end{table}

\subsection{Offline Cost}
\label{app:prep_cost}
The offline process of \name is parallelized across multiple GPUs. Using a workstation equipped with eight RTX 3090 GPUs, the process requires roughly 9 hours for Llama-3.1-8B-Instruct and 7.5 hours for Qwen3-4B-Instruct-2507.

\para{Baseline Offline Cost} On the same workstation, QERA takes about 1.1 hours for Llama-3.1-8B-Instruct.  While AquaPIC with 128 clusters takes about 9 hours, this is a one-time offline cost that produces 128 specialized compensator sets per block, and each additional cluster adds about 3.7 minutes on average. Note that the official QERA implementation does not use multiple GPUs efficiently and took more than 20 hours in our setup, so we used our own multi-GPU implementation of QERA.

\para{Time Breakdown} The reported times are end-to-end and include calibration activation forwarding, the output-error-based clustering iterations with per-cluster compensator fitting, and partition estimator training. Calibration activation forwarding takes about 0.6 hours, about 8.2 hours for the clustering iterations, and 0.2 hours for estimator training. Because tokens are partitioned rather than duplicated across clusters, Hessian accumulation costs the same as for a single compensator. The per-cluster overhead is mainly the Cholesky factorization and SVD, while randomized SVD and early exiting keep this cost modest.

\section{Runtime Implementation Details}
For the quantized low-rank compensation path of \name, the GemLite~\citep{gemlite} kernel is used for efficient W8A16 or W4A16 GEMV. The quantized GEMV paths for the linear layers utilize the state-of-the-art kernels for each quantization method: GuidedQuant uses the highly optimized non-uniform scalar kernel from Any-Precision LLM~\citep{park2024any}, and QuIP\# uses the official E8P12 GEMV kernel.

\name captures an LLM decoding iteration in a single CUDA graph. Two reusable compensator buffers, one for attention and one for FFN, serve all layers. Prefetching overlaps with the preceding block, with graph dependencies enforcing proper buffer usage.

On discrete GPU setups, the compensators are preloaded into mapped page-locked host memory. A custom CUDA kernel fuses estimator argmax with gathering the selected record
into device memory, avoiding per-block CPU coordination. Gather kernels execute on two auxiliary CUDA streams. Cross-stream dependencies are expressed through CUDA events, forming graph dependencies that enforce safe buffer reuse and completion of each gather before compensation.

On unified memory setups, two persistent CPU workers perform SSD reads. After the GPU identifies the cluster, it publishes the cluster ID and a request flag in mapped page-locked host memory. CPU workers poll the request flag and publish a ready flag after completing the read. The ready flag is read by the GPU by a batch memory operation node, \texttt{cuGraphAddBatchMemOpNode}. Explicit graph dependencies order publication before the wait and compensation after it, preserving graph replay without GPU polling kernels. 

SSD reads use \texttt{O\_DIRECT} with 4-KiB-aligned records and buffers. Buffers are registered with \texttt{io\_uring} and reused for batched
fixed-buffer reads, using 64-KiB chunks and a queue depth of 64 per buffer. Mapped page-locked buffers let the GPU directly consume read destinations, eliminating an additional host-to-device copy. We also pin the process and its workers to a specific CPU core to mitigate the long I/O completion delays observed on our platform.

\section{Additional Evaluations}
\label{app:sensitivity}

\subsection{Calibration Set Sensitivity}
\label{app:calset}

We additionally assess the calibration-set sensitivity on Qwen3-4B-Instruct-2507 using the Pile~\citep{pile} and C4~\citep{c4} with 2-bit QuIP\# quantization. All compensators are in 16-bit, and prefetching is disabled.
As shown in Table~\ref{tab:app-calset}, \name achieves similar gains over the uncompensated quantized model at both ranks on WikiText2 and C4 across calibration sets, suggesting limited sensitivity to the choice of calibration corpus.

\begin{table}[htbp]
\centering
\footnotesize
\setlength{\tabcolsep}{4pt}
\renewcommand{\arraystretch}{1.12}
\caption{Perplexity evaluation using different calibration sets.}
\label{tab:app-calset}
\begin{tabular}{@{}c*{6}{c}@{}}
\toprule
\textbf{Config} &
\multicolumn{3}{c}{\textbf{WikiText2} ($\downarrow$)} &
\multicolumn{3}{c}{\textbf{C4} ($\downarrow$)} \\
\cmidrule(lr){2-4} \cmidrule(l){5-7}
\multicolumn{1}{@{}r}{\textit{Calibration Set}} & Pile & C4 & RedPajama & Pile & C4 & RedPajama \\
\midrule
16-bit Original & 10.06 & 10.06 & 10.06 & 17.20 & 17.20 & 17.20 \\
2-bit Base & 14.57 & 14.09 & 14.24 & 22.87 & 22.43 & 22.59 \\
\midrule
\name $R=32$ & 12.61 & 12.52 & 12.51 & 20.29 & 19.99 & 20.23 \\
\name $R=64$ & 12.32 & 12.26 & 12.22 & 19.92 & 19.68 & 19.90 \\
\bottomrule
\end{tabular}
\end{table}

\subsection{Effect of Quantizing Compensators}
\label{app:quantize_lrc}
We evaluate the effect of compensator quantization on \name. For 8-bit, symmetric INT8 quantization is used. For 4-bit, GPTQ is applied to the optimized low-rank compensators.

Table~\ref{tab:app-comp_quant} compares the perplexity of 16-bit, 8-bit, and 4-bit compensators on Llama-3.1-8B-Instruct and Qwen3-4B-Instruct-2507 with 2-bit GuidedQuant and QuIP\# weights.

\begin{table}[htbp]
\centering
\footnotesize
\setlength{\tabcolsep}{2pt}
\renewcommand{\arraystretch}{1.12}
\caption{Effect of compensator quantization on perplexity for Llama-3.1-8B-Instruct and Qwen3-4B-Instruct-2507 with 2-bit base models. The columns within each rank group indicate compensator precision.}
\label{tab:app-comp_quant}
\begin{tabular}{@{}*{11}{c}@{}}
\toprule
\multirow{2}{*}{\textbf{Model}} &
\makecell[c]{\textbf{Quant.}\\\textbf{method}} &
\textbf{Dataset} &
\makecell[c]{\textbf{Original}\\\textbf{16 bit}} &
\makecell[c]{\textbf{Base}\\\textbf{2 bit}} &
\multicolumn{3}{c}{\name ($R=32$)} &
\multicolumn{3}{c}{\name ($R=64$)} \\
\cmidrule(lr){6-8} \cmidrule(l){9-11}
& \multicolumn{4}{r}{\textit{Compensator Precision}} & 16 bit & 8 bit & 4 bit & 16 bit & 8 bit & 4 bit \\
\midrule
\multirow{4}{*}{\makecell[c]{Llama-3.1-\\8B-Instruct}} &
\multirow{2}{*}{\makecell[c]{Guided\\Quant}} & WikiText2 ($\downarrow$) & 7.22 & 40.01 & 26.76 & 26.75 & 27.12 & 22.11 & 22.11 & 22.54 \\
& & C4 ($\downarrow$) & 11.48 & 44.60 & 29.06 & 29.07 & 29.60 & 25.71 & 25.71 & 26.33 \\
\cmidrule(l){2-11}
& \multirow{2}{*}{QuIP\#} & WikiText2 ($\downarrow$) & 7.22 & 13.45 & 10.60 & 10.60 & 10.63 & 10.26 & 10.26 & 10.29 \\
& & C4 ($\downarrow$) & 11.48 & 22.09 & 17.55 & 17.56 & 17.57 & 17.00 & 17.01 & 17.04 \\
\midrule
\multirow{4}{*}{\makecell[c]{Qwen3-4B-\\Instruct-2507}} &
\multirow{2}{*}{\makecell[c]{Guided\\Quant}} & WikiText2 ($\downarrow$) & 10.06 & 51.31 & 37.14 & 37.17 & 37.75 & 31.63 & 31.62 & 32.22 \\
& & C4 ($\downarrow$) & 17.20 & 42.53 & 28.63 & 28.64 & 28.93 & 26.12 & 26.12 & 26.45 \\
\cmidrule(l){2-11}
& \multirow{2}{*}{QuIP\#} & WikiText2 ($\downarrow$) & 10.06 & 14.24 & 12.48 & 12.48 & 12.47 & 12.21 & 12.20 & 12.21 \\
& & C4 ($\downarrow$) & 17.20 & 22.59 & 20.29 & 20.29 & 20.25 & 19.98 & 19.97 & 19.96 \\
\bottomrule
\end{tabular}
\end{table}

\subsection{Effect of Prefetching}
As \name uses the residual activations as inputs to an estimator, we evaluate the increase in perplexity from using residuals. Table~\ref{tab:pp_prefetch} compares perplexity with prefetching on and off, using 16-bit compensators. With prefetching disabled, the block's immediate input is used as the input for the estimator. The results indicate that using the residual preserves most of the performance gains while enabling efficient prefetching.

\begin{table}[ht]
\centering
\footnotesize
\setlength{\tabcolsep}{2.5pt}
\renewcommand{\arraystretch}{1.12}
\caption{Effect of prefetching on perplexity on Llama-3.1-8B-Instruct. The numbers in parentheses indicate the delta between prefetching enabled and disabled.}

\begin{tabular}{@{}ccc*{4}{r}@{}}
\toprule
\textbf{Bits} &
\makecell[c]{\textbf{Quantization}\\\textbf{Method}} &
\textbf{Prefetching} &
\multicolumn{2}{c}{Wiki($\downarrow$)} & \multicolumn{2}{c}{C4($\downarrow$)} \\
\cmidrule(lr){4-5} \cmidrule(lr){6-7}
\multicolumn{3}{r}{\textit{Rank}} & \multicolumn{1}{c}{32} & \multicolumn{1}{c}{64} & \multicolumn{1}{c}{32} & \multicolumn{1}{c}{64} \\
\midrule
\multirow{4}{*}{2} & \multirow{2}{*}{\makecell[c]{GuidedQuant}} & Disabled & \multicolumn{1}{l}{26.66} & \multicolumn{1}{l}{21.90} & \multicolumn{1}{l}{28.70} & \multicolumn{1}{l}{25.32} \\
 &  & Enabled & 26.76 (0.10) & 22.11 (0.21) & 29.06 (0.36) & 25.71 (0.39) \\
\cmidrule(l){2-7}
 & \multirow{2}{*}{QuIP\#} & Disabled & \multicolumn{1}{l}{10.31} & \multicolumn{1}{l}{10.03} & \multicolumn{1}{l}{16.77} & \multicolumn{1}{l}{16.35} \\
 &  & Enabled & 10.60 (0.29) & 10.26 (0.23) & 17.55 (0.78) & 17.00 (0.65) \\
\midrule
\multirow{4}{*}{3} & \multirow{2}{*}{\makecell[c]{GuidedQuant}} & Disabled & \multicolumn{1}{l}{8.32} & \multicolumn{1}{l}{8.21} & \multicolumn{1}{l}{13.73} & \multicolumn{1}{l}{13.56} \\
 &  & Enabled & 8.33 (0.01) & 8.23 (0.02) & 13.76 (0.03) & 13.60 (0.04) \\
\cmidrule(l){2-7}
 & \multirow{2}{*}{QuIP\#} & Disabled & \multicolumn{1}{l}{7.95} & \multicolumn{1}{l}{7.92} & \multicolumn{1}{l}{13.08} & \multicolumn{1}{l}{13.00} \\
 &  & Enabled & 7.96 (0.01) & 7.93 (0.01) & 13.09 (0.01) & 13.01 (0.01) \\
\bottomrule
\end{tabular}

\label{tab:pp_prefetch}
\end{table}

\subsection{Different Cluster Counts}
\label{app:cluster_count}

We evaluate the effect of the number of clusters per block, $C\in\{32,64,128\}$, using Qwen3-4B-Instruct-2507 quantized to 2 bits with QuIP\# and compensation ranks $R\in\{32,64\}$. Compensators are in 16-bit.
Table~\ref{tab:app-cluster_count} reports perplexity on WikiText2 and C4.
All tested configurations improve over the uncompensated quantized model, and 128 clusters yield the lowest perplexity at each rank on both datasets; perplexity generally decreases as the number of clusters increases.

\begin{table}[tbh]
\centering
\footnotesize
\setlength{\tabcolsep}{4pt}
\renewcommand{\arraystretch}{1.12}
\caption{Perplexity on Qwen3-4B-Instruct-2507 with different cluster counts. The columns within each rank group indicate the number of clusters $C$.}
\label{tab:app-cluster_count}
\begin{tabular}{@{}lcc*{6}{r}@{}}
\toprule
\multirow{2}{*}{\textbf{Dataset}} &
\multirow{2}{*}{\makecell[c]{\textbf{Original}\\\textbf{16 bit}}} &
\multirow{2}{*}{\makecell[c]{\textbf{QuIP\#}\\\textbf{2 bit}}} &
\multicolumn{3}{c}{\name ($R=32$)} &
\multicolumn{3}{c}{\name ($R=64$)} \\
\cmidrule(lr){4-6} \cmidrule(l){7-9}
& & & $C=32$ & $C=64$ & $C=128$ & $C=32$ & $C=64$ & $C=128$ \\
\midrule
WikiText2 ($\downarrow$) & 10.06 & 14.24 & 12.62 & 12.64 & 12.51 & 12.41 & 12.32 & 12.22 \\
C4 ($\downarrow$) & 17.20 & 22.59 & 20.43 & 20.36 & 20.23 & 20.10 & 19.98 & 19.90 \\
\bottomrule
\end{tabular}
\end{table}

\subsection{Component Ablation Study}
We evaluate the end-to-end effect of \name's components. The K-means configuration uses K-means clustering instead of output-error-aligned clustering and uses the centroids as its estimator. The Centroid configuration uses \name's output-error-aligned clusters but replaces the MLP estimator with input centroids. All other settings follow the Ours setup in Table~\ref{tab:pp}. Table~\ref{tab:app-component_ablation} reports WikiText2 perplexity with 2-bit GuidedQuant.

\begin{table}[htbp]
\centering
\footnotesize
\setlength{\tabcolsep}{4pt}
\renewcommand{\arraystretch}{1.12}
\caption{Component ablation study: WikiText2 perplexity ($\downarrow$) with 2-bit GuidedQuant.}
\label{tab:app-component_ablation}
\begin{tabular}{@{}*{5}{c}@{}}
\toprule
\multirow{2}{*}{\textbf{Config}} &
\multicolumn{2}{c}{\textbf{Llama-3.1-8B-Instruct}} &
\multicolumn{2}{c}{\textbf{Qwen3-4B-Instruct-2507}} \\
\cmidrule(lr){2-3} \cmidrule(l){4-5}
& \multicolumn{1}{c}{$R=32$} & \multicolumn{1}{c}{$R=64$}
& \multicolumn{1}{c}{$R=32$} & \multicolumn{1}{c}{$R=64$} \\
\midrule
QERA & 29.33 & 24.73 & 40.08 & 32.51 \\
Centroid & 28.44 & 24.29 & 39.32 & 34.46 \\
K-means & 28.61 & 24.05 & 38.85 & 34.21 \\
\name & \textbf{26.75} & \textbf{22.54} & \textbf{37.17} & \textbf{32.22} \\
\bottomrule
\end{tabular}
\end{table}

The results demonstrate the effectiveness of \name's design choices. The Centroid configuration yields limited end-to-end improvements, suggesting that the centroid-based estimator is less effective at selecting the appropriate partition. The K-means configuration, whose partitions are not aligned with the output-error objective, also underperforms \name.

\subsection{Prefill Latency Overhead}
Table~\ref{tab-app:prefill_latency} reports the prefill latency of 2-bit QuIP\# Llama-3.1-8B-Instruct, following the WikiText-2 evaluation setup of Table~\ref{tab:pp}. Host-memory prefetching is utilized for RTX 4060 and SSD prefetching for Jetson Orin NX.

\begin{table}[h]
\centering
\footnotesize
\setlength{\tabcolsep}{4pt}
\renewcommand{\arraystretch}{1.10}
\caption{Prefill latency on Llama-3.1-8B-Instruct with 2-bit QuIP\#. Rank 32 and Rank 64 use 8-bit and 4-bit compensators, respectively. Overhead is measured relative to GPU-resident compensation.}
\label{tab-app:prefill_latency}

\begin{tikzpicture}[remember picture]
\node[inner sep=0pt, outer sep=0pt] (latency-table) {
\begin{tabular}{@{}c*{6}{c}@{}}
\toprule
\multirow{2}{*}{\textbf{Rank}} &
\multicolumn{3}{@{\tikz[remember picture,overlay]{\coordinate (latency-config-boundary);}\hspace{\tabcolsep}}c@{\hspace{\tabcolsep}\tikz[remember picture,overlay]{\coordinate (latency-device-boundary);}}}{\textbf{RTX 4060 + Host Memory}} &
\multicolumn{3}{c}{\textbf{Jetson Orin NX + SSD}} \\
\cmidrule(lr){2-4} \cmidrule(lr){5-7}
 & \makecell[c]{\textbf{GPU }\textbf{Resident}} & \textbf{Ours} & \textbf{Overhead}
 & \makecell[c]{\textbf{GPU }\textbf{Resident}} & \textbf{Ours} & \textbf{Overhead} \\
\midrule
 & \multicolumn{3}{c}{Uncompensated Prefill Time: $1893.4$~ms}
 & \multicolumn{3}{c}{Uncompensated Prefill Time: $8128.7$~ms} \\
\cmidrule(lr){2-4} \cmidrule(lr){5-7}
32 & 1992.5~ms & 2058.9~ms & 3.3\% & 8457.2~ms & 9247.1~ms & 9.3\% \\
64 & 2050.5~ms & 2097.0~ms & 2.3\% & 8692.5~ms & 9529.8~ms & 9.6\% \\
\bottomrule
\end{tabular}%
};
\draw[line width=\arrayrulewidth]
  (latency-config-boundary |- latency-table.north) --
  (latency-config-boundary |- latency-table.south);
\draw[line width=\arrayrulewidth]
  (latency-device-boundary |- latency-table.north) --
  (latency-device-boundary |- latency-table.south);
\end{tikzpicture}

\end{table}

Relative to GPU-resident compensation, prompt compensation adds only a small prefill overhead, indicating that prompt tokens can be compensated efficiently in practice. The paper focuses on the decoding phase, which typically dominates end-to-end latency in local inference. The prefill overhead is incurred once per prompt and is amortized as more tokens are generated.

\section{Routing Error Analysis}
\label{app:routing_error}

We analyze routing errors on 2-bit GuidedQuant Llama-3.1-8B-Instruct with rank-64 compensators, using RedPajama for clustering and WikiText-2 for evaluation. We consider \texttt{q\_proj} and \texttt{up\_proj} of Layer 16 listed in Table~\ref{tab:estimator_acc}. For each token input $\vx$ and partition $c$, we compute the output error reduction
\[
\lVert \mathbf{W}\vx - \hat{\mathbf{W}}\vx \rVert_2
- \lVert \mathbf{W}\vx - (\hat{\mathbf{W}} + \mathbf{B}_c\mathbf{A}_c)\vx \rVert_2,
\]
i.e., the output error norm of the quantized layer minus that obtained with the compensator of partition $c$. For each token, we rank all 128 partitions from best to worst and then average the error reduction of the $i$-th best partition over all tokens ($i=1,\ldots,128$). We compare these rank-wise means with the mean error reduction of the partition selected by the estimator. We evaluate two settings: using the block's actual input (Estimator) and using the pre-block residual as in prefetching (Residual estimator).

\begin{figure}[h]
    \centering
    \includegraphics[width=1.0\linewidth]{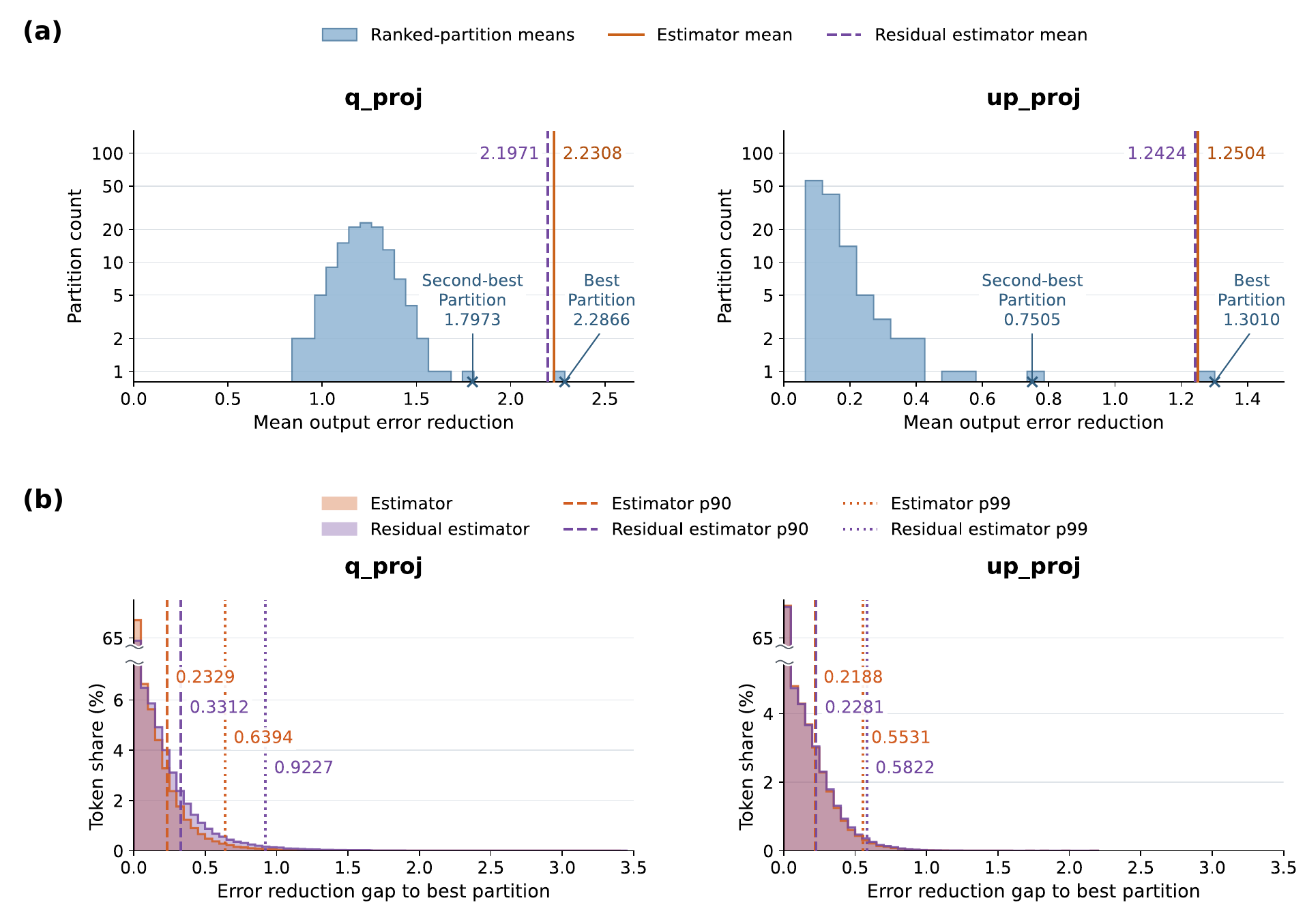}
    \caption{Routing error analysis for \texttt{q\_proj} and \texttt{up\_proj} of Layer 16 with rank-64 compensators. (a) Histogram of the 128 rank-wise mean output error reductions, with the two estimator means shown as vertical lines. (b) Token-wise distributions of the error reduction gap to the best partition, with the 90th and 99th percentiles marked.}
    \label{fig-app:dist}
\end{figure}

Figure~\ref{fig-app:dist}(a) yields three observations. First, selecting the best partition is important: even the second-best partition achieves only 58--79\% of the best partition's mean error reduction.

Second, both estimators remain close to the best partition. The Estimator retains 96.1--97.6\% of the best partition's mean error reduction, and the Residual estimator retains 95.5--96.1\%.

Third, all 128 rank-wise means are positive for both projections. Even the worst-ranked partition reduces the output error on average, indicating that a routing error typically reduces the compensation gain rather than increasing the error relative to the quantized layer. Together, these observations indicate a small average cost from routing errors, including when predictions use the pre-block residual.

To assess whether these averages conceal rare high-cost errors, Figure~\ref{fig-app:dist}(b) shows the token-wise distribution of the error reduction gap to the best partition, defined as the best partition's error reduction minus that of the selected partition, with the 90th and 99th percentiles marked. More than 60\% of tokens fall in the first bin, which contains all correctly routed tokens with zero gap. For the Estimator, the share of correctly routed tokens corresponds to the top-1 accuracies in Table~\ref{tab:estimator_acc}. Beyond the first bin, the token share decreases monotonically, with no secondary mode at large gaps, indicating that high-cost routing errors are rare.

With residual-based early prediction, the \texttt{up\_proj} distribution nearly overlaps with that of the Estimator. The \texttt{q\_proj} distribution shifts moderately toward larger gaps, yet the Residual estimator still retains 96.1\% of the best partition's mean error reduction for \texttt{q\_proj}. This is consistent with the small perplexity increase of 0.10--0.39 from prefetching in the 2-bit GuidedQuant rows of Table~\ref{tab:pp_prefetch}.

\newpage
\section{Clustering Algorithm of \name}
\label{app:alg}
Algorithm~\ref{alg} describes the clustering procedure for one Attention/FFN block, with shared token assignments across its linear layers $\sL$.
The $N$ columns of $\mathbf{Z}$ contain the block inputs used for initialization, while $\mathbf{X}_{\ell}=[\bm{x}_{\ell,1},\ldots,\bm{x}_{\ell,N}]$ contains the corresponding inputs to linear layer $\ell$.
Partition $0$ uses a fixed fallback compensator fitted to all calibration inputs; only partitions $1,\ldots,C-1$ are updated during clustering.

\begin{algorithm}[H]
  \definecolor{commentcolor}{HTML}{6A9955}
  \caption{Clustering Algorithm of \name}
  \label{alg}
  \begin{algorithmic}
  \raggedright
    \State {\bfseries Input:} Block inputs $\mathbf{Z}$, layer inputs and weights $\{\mathbf{X}_{\ell},\mathbf{W}_{\ell},\hat{\mathbf{W}}_{\ell}\}_{\ell\in\sL}$, number of partitions $C$, rank $R$; damping $\lambda>0$; maximum iterations $I_{\max}$; stopping threshold $\tau$
    \State {\bfseries Output:} Assignments $\bm{z}$; compensators $\Theta=\{(\mathbf{A}_{\ell,c},\mathbf{B}_{\ell,c})\}_{\ell\in\sL,\,1\leq c\leq C}$

    \State
    {\color{commentcolor}{\State // Hessian-Weighted Low-Rank Compensator Fitting}}
    \Function{Fit}{$\Delta\mathbf{W},\mathbf{X},R,\lambda$}
        \State $\mathbf{H}\leftarrow\mathbf{X}\mathbf{X}^{\top}$
        \State
        $\mathbf{L}\leftarrow\Call{Cholesky}{\mathbf{H}+\lambda\mathbf{I}}$
        \State $(\mathbf{U}_R,\boldsymbol{\Sigma}_R,\mathbf{V}_R^{\top})\leftarrow\Call{RandomizedSVD}{\Delta\mathbf{W}\mathbf{L},R}$
        \State $\mathbf{B}\leftarrow\mathbf{U}_R\sqrt{\boldsymbol{\Sigma}_R}$; $\mathbf{A}\leftarrow\sqrt{\boldsymbol{\Sigma}_R}\mathbf{V}_R^{\top}\mathbf{L}^{-1}$
        \State \Return $(\mathbf{A},\mathbf{B})$
    \EndFunction

    \State
    {\color{commentcolor}{\State // Pre-clustering and Compensator Initialization}}

    \State Sample $\mathbf{P}\in\mathbb{R}^{K\times p}$ where $ P_{i,j}\overset{\mathrm{i.i.d.}}{\sim}\mathcal{N}(0,1)/\sqrt{K}$
    \State $\bm{z}\leftarrow\Call{K-means}{\mathbf{P}^{\top}\mathbf{Z},C-1}$

    \For{$\ell\in\sL$}
        \State $\Delta\mathbf{W}_{\ell}\leftarrow\mathbf{W}_{\ell}-\hat{\mathbf{W}}_{\ell}$
        
        \State
        $d_{\ell}\leftarrow\|\mathbf{W}_{\ell}\mathbf{X}_{\ell}\|_F^2$
        
        \State $(\mathbf{A}_{\ell,0},\mathbf{B}_{\ell,0})\leftarrow\Call{Fit}{\Delta\mathbf{W}_{\ell},\mathbf{X}_{\ell},R,\lambda}$ 
        
        \For{$c\in\{1,\ldots,C-1\}$}
            \State $\mathbf{X}_{\ell,c}$$\leftarrow$Stack($\bm{x}_{\ell,i}$ for ${i{\in}\{i~|~z_i=c\}}$)
            \State $(\mathbf{A}_{\ell,c},\mathbf{B}_{\ell,c})\leftarrow\Call{Fit}{\Delta\mathbf{W}_{\ell},\mathbf{X}_{\ell,c},R,\lambda}$
        \EndFor
    
    \EndFor

    \State
    {\color{commentcolor}{\State // Output-Error-Based Assignment and Compensator Updates}}
    \For{$t=1,\ldots,I_{\max}$}
        \State $\bm{z}^{\mathrm{old}}\leftarrow\bm{z}$
        \State $e_{i,c}\leftarrow\displaystyle\sum_{\ell\in\sL}\frac{\|(\Delta\mathbf{W}_{\ell}-\mathbf{B}_{\ell,c}\mathbf{A}_{\ell,c})\bm{x}_{\ell,i}\|_2^2}{d_{\ell}}$ for all $i,c$
        \State $z_i\leftarrow\argmin_{c\in\{0,\ldots,C-1\}}e_{i,c}$ for $i=1,\ldots,N$
        \For{$c\in\{1,\ldots,C-1\}$}
            \State $\mathbf{X}_{\ell,c}$$\leftarrow$Stack($\bm{x}_{\ell,i}$ for ${i{\in}\{i~|~z_i=c\}}$)
            \State $(\mathbf{A}_{\ell,c},\mathbf{B}_{\ell,c})\leftarrow\Call{Fit}{\Delta\mathbf{W}_{\ell},\mathbf{X}_{\ell,c},R,\lambda}$
        \EndFor
        \State $\rho\leftarrow|\{i~|~z_i\neq z_i^{\mathrm{old}}\}|/N$
        \If{$\rho<\tau$}
            \State \textbf{break}
        \EndIf
    \EndFor
    \State \Return $\bm{z},\Theta$

  \end{algorithmic}
\end{algorithm}

\end{document}